\pdfoutput=1
\PassOptionsToPackage{table}{xcolor}           
\PassOptionsToPackage{capitalize}{cleveref}    
\PassOptionsToPackage{nobottomtitles*}{titlesec}  
\PassOptionsToPackage{headheight=13.5mm,headsep=3mm}{geometry}  
\documentclass{bytedance_seed}

\usepackage{amsmath}
\usepackage{amssymb}
\usepackage{mathtools}
\usepackage{amsthm}
\usepackage{xurl}
\usepackage{pifont}
\usepackage{float}

\makeatletter
\renewcommand{\bffont}{\ifdim\f@size pt<8.8pt\else\fontsize{8.8}{10}\selectfont\fi}
\makeatother

\fancypagestyle{firststyle}{%
  \fancyhead{}%
  \fancyhead[C]{%
    \includegraphics[height=10.8mm]{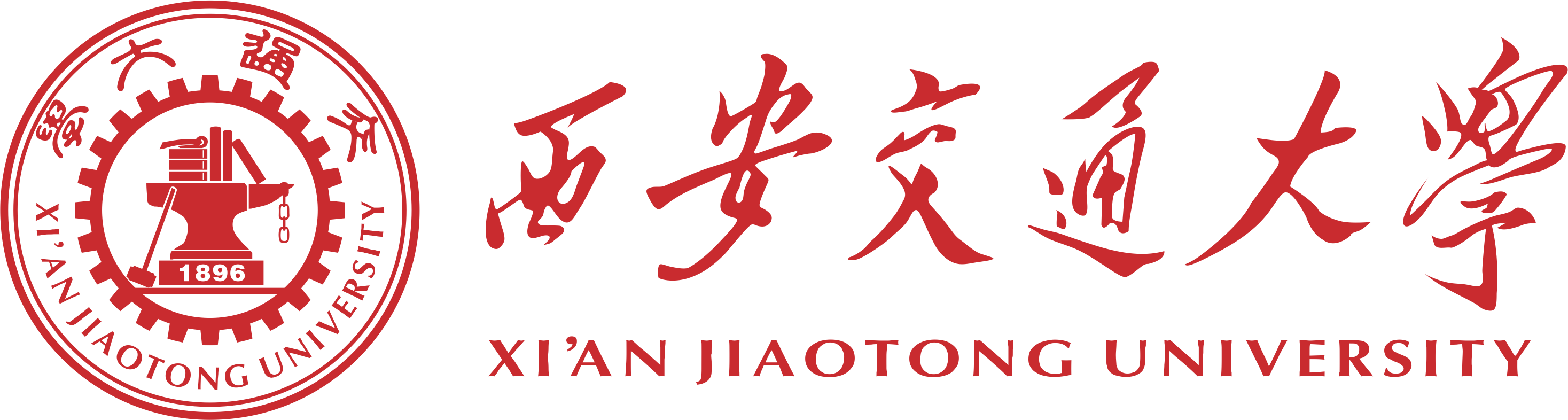}\hfill
    \includegraphics[height=10.8mm]{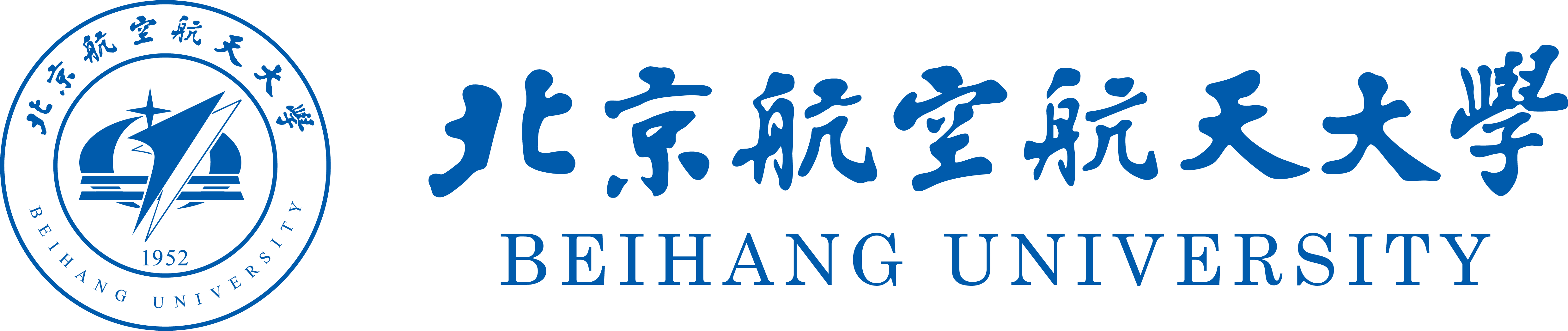}\hfill
    \includegraphics[height=10.8mm]{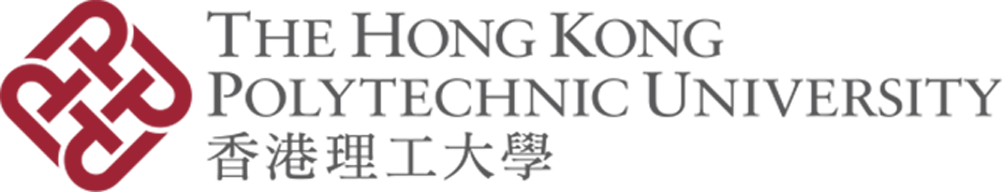}}%
}

\theoremstyle{definition}

\newcommand{\tagname}[1]{\texttt{<#1>}}
\newcommand{\ctag}[1]{\texttt{</#1>}}
\newcommand{\tool}{\texttt{put\_away\_document}}
\definecolor{methodshade}{HTML}{F0E6FF}
\definecolor{groupshade}{HTML}{F1F1F4}
\definecolor{cicolor}{HTML}{555D63}
\newcommand{\best}[1]{{\bfseries\boldmath #1}}  
\newcommand{\ci}[2]{{\scriptsize\textcolor{cicolor}{$[#1, #2]$}}}
\newcommand{\resultci}[2]{\shortstack{#1\\[-1pt]#2}}
\newcommand{\tableformat}{\small\setlength{\tabcolsep}{5pt}\renewcommand{\arraystretch}{1.12}}
\newcommand{\cmark}{\ding{51}}
\newcommand{\xmark}{\ding{55}}

\definecolor{casepurple}{HTML}{7254B5}
\definecolor{casegray}{HTML}{5D6973}
\newcommand{\casecorrect}{\textcolor{green!45!black}{\cmark}}
\newcommand{\casewrong}{\textcolor{red!70!black}{\xmark}}
\newtcolorbox{casepanel}[2]{enhanced, colback=white, colframe=black!18, boxrule=0.4pt, arc=1.5pt,
  left=4pt, right=4pt, top=3pt, bottom=3pt, colbacktitle=groupshade, coltitle=black, fonttitle=\small,
  toptitle=1.5pt, bottomtitle=1.5pt, title={\textbf{#1}\hfill{\footnotesize\color{casegray}#2}}}
\newtcolorbox{casenotes}{enhanced, colback=methodshade, colframe=methodshade, boxrule=0pt, arc=1pt,
  left=2.5pt, right=2.5pt, top=1.5pt, bottom=1.5pt, before skip=1pt, after skip=1pt}
\newtcolorbox{casetrace}{enhanced, colback=black!3, colframe=black!3, boxrule=0pt, arc=1pt,
  left=2.5pt, right=2.5pt, top=1.5pt, bottom=1.5pt, before skip=1pt, after skip=1pt}
\newcommand{\casehead}[2]{{\footnotesize\textbf{\textcolor{#1}{#2}}}\par}
\newcommand{\casefoot}[3]{\par\vspace{1pt}{\scriptsize\textcolor{casegray}{#1 steps \textperiodcentered{} #2\,s} #3}}
\newcommand{\casehide}[1]{\par\vspace{1pt}{\scriptsize\textcolor{casepurple}{\textit{notes end at step #1,
  document hidden}}}\par\vspace{1pt}}
\newcommand{\casecosts}[1]{{\scriptsize\textcolor{casegray}{Vanilla thinking \csname case#1vanillasteps\endcsname{}
  steps, \csname case#1vanillatime\endcsname\,s \csname case#1vanillamark\endcsname \quad DA
  \csname case#1dasteps\endcsname{} steps, \csname case#1datime\endcsname\,s \csname case#1damark\endcsname \quad
  Vanilla + SFT + cost RL \csname case#1vrlsteps\endcsname{} steps, \csname case#1vrltime\endcsname\,s
  \csname case#1vrlmark\endcsname \quad \textcolor{casepurple}{Closed-book + SFT + cost RL
  \csname case#1cbsteps\endcsname{} steps, \csname case#1cbtime\endcsname\,s} \csname case#1cbmark\endcsname}}}
\newcommand{\casecb}[1]{\begin{casenotes}\scriptsize\textbf{Notes.} \csname case#1notes\endcsname\end{casenotes}
  \casehide{\csname case#1hidden\endcsname}
  \begin{casetrace}\scriptsize \csname case#1after\endcsname\end{casetrace}}

\newcommand{\casebooksvanilla}{Final check of the text: ``What distinguishes mixed method from multi-method research is the priority awarded to integrating information from multiple sources of data.'' [\ldots] I'll double check the exact wording in the text to be precise. [\ldots] Text: ``What distinguishes mixed method from multi-method research is the priority awarded to integrating information from multiple sources of data.'' [\ldots] Perfect. I will output exactly that.}
\newcommand{\casebooksnotes}{Mixed method research prioritizes and emphasizes the purposeful integration of information from multiple sources of data (qualitative and quantitative), analytical procedures, methods, and/or perspectives [\ldots] In contrast, multi-method research incorporates multiple sources of data and/or methods but does not integrate them in a substantive or meaningful way during analysis and interpretation.}
\newcommand{\casebooksafter}{From my context notes, I know that the key difference is that mixed method research prioritizes the purposeful integration of data, methods, and analytical procedures, whereas multi-method research simply uses multiple sources/methods without integrating them substantively.}
\newcommand{\casebooksquestion}{In Elizabeth G. Creamer’s book Advancing Grounded Theory with Mixed Methods, what key feature distinguishes mixed method research from multi-method research?}

\newcommand{\casebooksvanillasteps}{1,468}
\newcommand{\casebooksvanillatime}{3.81}
\newcommand{\casebooksvanillamark}{\casecorrect}
\newcommand{\casebookscbsteps}{282}
\newcommand{\casebookscbtime}{0.28}
\newcommand{\casebookscbmark}{\casecorrect}

\newcommand{\casebookshidden}{104}

\newcommand{\casebooksprompt}{215K}
\newcommand{\casebooksratio}{0.07}
\newcommand{\casebooksrepeats}{7}

\newcommand{\casenephewvanilla}{But the question says ``start eighth grade''. Let's check the exact wording in the prompt. [\ldots] The question might be slightly misphrased or refers to ``graduation ceremony''. [\ldots] Given the context says ``graduation ceremony last month'', the intended answer is likely ``Last month''. [\ldots] So the answer is (A) Last month.}
\newcommand{\casenephewnotes}{The user's nephew Jack's eighth grade graduation ceremony occurred last month}
\newcommand{\casenephewafter}{Based on the context, I know the user's nephew Jack had his eighth grade graduation ceremony last month, which means he just finished eighth grade. So eighth grade would have started about a year ago. [\ldots] I should select option (B).}
\newcommand{\casenephewevidence}{I'm still feeling a bit guilty about missing my nephew Jack's eighth grade graduation ceremony last month.}
\newcommand{\casenephewquestion}{When did the user's nephew start eighth grade?}
\newcommand{\casenephewoptions}{(A) Last month \quad (B) Last year \quad (C) Two years ago \quad (D) Three months ago}
\newcommand{\casenephewvanillasteps}{967}
\newcommand{\casenephewvanillatime}{1.47}
\newcommand{\casenephewvanillamark}{\casewrong}
\newcommand{\casenephewcbsteps}{294}
\newcommand{\casenephewcbtime}{0.14}
\newcommand{\casenephewcbmark}{\casecorrect}

\newcommand{\casenephewhidden}{77}

\newcommand{\casenephewprompt}{123K}

\newcommand{\casecustomsqwenquestion}{Under the Republic of Singapore Customs Act 1960 (2020 Revised Edition, informal consolidation version in force from 1 March 2024), what is the default maximum monetary amount of customs duties, excise duties, taxes, fees or other charges that the Director-General of Customs (or a customs officer they authorise for this purpose) may waive, if the Minister has not prescribed an alternative amount by order?}

\newcommand{\casecustomsqwenprompt}{137K}

\newcommand{\casecustomsgemmaprompt}{147K}

\newcommand{\caseelementsquestion}{In the BIG-bench evaluation of large language models on the periodic\_elements task, what is the identified reason that the largest tested model sometimes used outdated placeholder names (e.g., unununium instead of roentgenium for element 111, ununbium instead of copernicium for element 112) for elements with atomic numbers in the hundreds, rather than their current official names?}

\newcommand{\caseelementsprompt}{40K}

\title{Closed-Book Thinking: Cutting the Decoding Cost of Long-Context Reasoning with Notes}
\hypersetup{pdftitle={Closed-Book Thinking: Cutting the Decoding Cost of Long-Context Reasoning with Notes}}

\author[1,*]{Pengyu Li}
\author[1,*]{Zhitao Gao}
\author[1,\dagger]{Lingling Zhang}
\author[2]{Guotao Liang}
\author[3]{Jackie Zhao}
\author[4]{Chen Zheng}
\author[1]{Jun Liu}

\affiliation[1]{Xi'an Jiaotong University}
\affiliation[2]{Beihang University}
\affiliation[3]{The Hong Kong Polytechnic University}
\affiliation[4]{The Open University of China}

\contribution[*]{Equal contribution}
\contribution[\dagger]{Corresponding author}
\hypersetup{pdfauthor={\authorlist}}

\patchcmd{\mymaketitle}{\authorlist}
  {\parbox{0.8\linewidth}{\centering\authorlist\par}\par}{}{}
\patchcmd{\mymaketitle}{0.85\linewidth}{0.8\linewidth}{}{}

\abstract{
Long-context reasoning is expensive because every generated token reads the document's
key--value (KV) cache, even after the model has found the facts it needs.
Shortening the reply removes decoding steps, but every remaining step still reads the whole
document.
We introduce \emph{closed-book thinking}, a reading protocol that separates gathering evidence
from reasoning over it. A tool call records relevant facts from the document. At call
completion, the engine hides the document and skips its KV blocks for all remaining steps.
Self-distilled supervised fine-tuning and reinforcement learning with a KV-read penalty teach
the model to keep what the answer needs.
Across Qwen3.6-27B and Gemma-4-31B, with and without thinking, trained closed-book matches or
exceeds vanilla accuracy while reducing modeled decode time. On Qwen3.6-27B in thinking mode,
it uses 0.17$\times$ the decode time of vanilla thinking.
Under matched cost-aware training, vanilla decoding only shortens replies, whereas closed-book
also lowers per-step cost.
Document visibility is a dimension of efficient reasoning complementary to reply length.
}
\checkdata[Code]{\url{https://github.com/TiezMind/Closed-Book-Thinking}}
\checkdata[Contact email]{\email{lipengyu.tiez@stu.xjtu.edu.cn}}

\begin{document}
\maketitle


\section{Introduction}
\label{sec:intro}

Thinking models reason at length before they answer \citep{o1card,deepseekr1,qwen3}. For questions
about long documents, this improves accuracy but multiplies decoding cost. Every generated token
reads the document's key--value (KV) cache, even after the model has found the facts it needs.
Long inputs and long reasoning therefore compound one another. Under the roofline model of
\citet{da}, vanilla thinking takes $3.3$--$3.8\times$ the modeled decode time of non-thinking
generation (\cref{sec:cost,app:rows}).

Decode time is the number of decoding steps times the cost of a step. Length penalties and budgets
lower the first factor by cutting the reasoning itself \citep{l1,thinkprune,laser}. Eviction,
compression and sparse attention lower the second by reading fewer positions per step
\citep{h2o,snapkv,rkv,kvp,quest,nsa}. Declarative Attention \citep{da} lets the model
declare which document chunks to read next.
However, these methods either shorten reasoning or keep reading the document throughout generation.
We instead ask whether the model can stop reading the document altogether after gathering the needed facts.

\begin{figure*}[t]
\centering
\includegraphics[width=\textwidth]{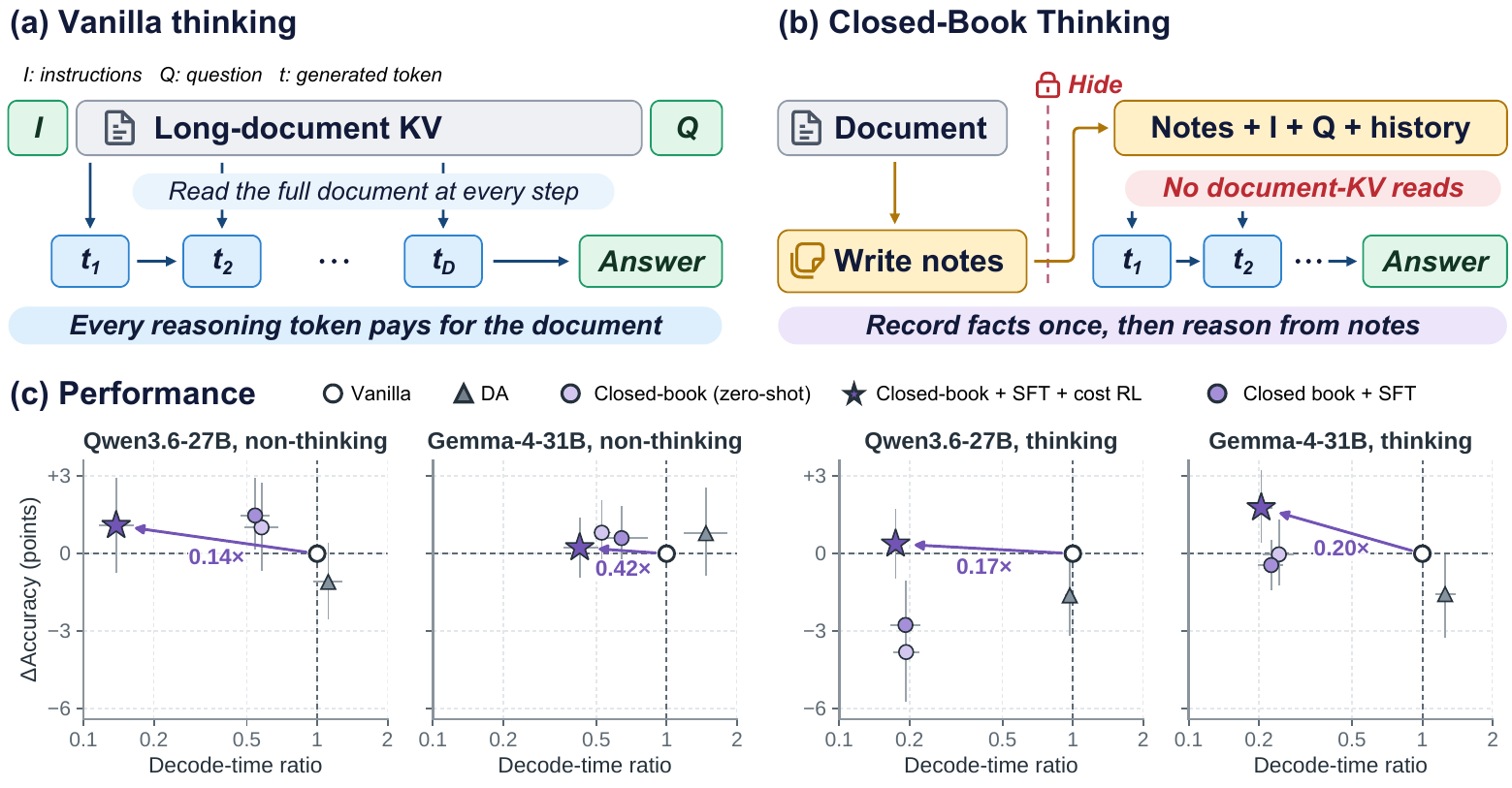}
\caption{\textbf{Reason from notes instead of rereading the document.}
(a)~Vanilla thinking reads document KV at every step.
(b)~Closed-book records the needed facts as notes in a tool call, then hides the document.
(c)~Accuracy change and modeled decode time relative to vanilla decoding of the same model and
mode, without and with thinking. Whiskers show 95\% intervals.}
\label{fig:motivation}
\end{figure*}

Human problem solvers offload memory demands onto notes and diagrams \citep{risko2016}.
Grouping information needed for an inference also reduces search
\citep{larkin1987}. We apply this perspective to long-context reasoning with
\emph{closed-book thinking}, or \emph{closed-book} for short (\cref{fig:motivation}).
A tool call records relevant facts as notes and marks the boundary for document access.
Subsequent reasoning operates over this compact working representation while the engine skips
document KV blocks (\cref{sec:method}).

Self-distilled supervised fine-tuning (SFT) warm-starts the protocol, and reinforcement
learning (RL) optimizes answer accuracy under a KV-read penalty. Across both model families and
both decoding modes, trained closed-book matches or exceeds vanilla accuracy at
$0.14$--$0.42\times$ vanilla's modeled decode time (\cref{tab:main}). On Qwen3.6-27B with
thinking, it matches vanilla thinking accuracy at $0.17\times$ the modeled decode time and
beats non-thinking vanilla at lower cost. On Gemma-4-31B with thinking, trained closed-book
exceeds vanilla thinking accuracy. Without training, closed-book already reduces decode time at
vanilla accuracy in both non-thinking settings and on Gemma-4-31B with thinking.

Matched-training comparisons across all settings isolate the source of these savings
(\cref{tab:matched}). Under the same SFT and cost RL, vanilla decoding shortens replies but
leaves per-step cost near the untrained level. Closed-book instead cuts per-step cost in every
setting (\cref{fig:mechanism}b). In non-thinking mode, further shortening hurts vanilla
accuracy, whereas closed-book preserves it through cheaper steps. In thinking mode, closed-book
runs faster than trained vanilla on both models, and its advantage grows with document length
(\cref{sec:ablation,sec:strata}). Against trained vanilla, closed-book also improves accuracy on
Gemma-4-31B with a modest accuracy trade-off on Qwen3.6-27B.

Our contributions are:
\begin{itemize}
\item We introduce closed-book thinking, a protocol that ends document access once the model
finishes taking notes. Self-distilled SFT and read-cost RL train the model to reason from
these notes (\cref{sec:method}).
\item We show that trained closed-book matches or exceeds vanilla accuracy at lower modeled
decode time. This holds for both evaluated model families, with and without thinking
(\cref{sec:results}).
\begin{samepage}
\item We show that closed-book lowers per-step cost, while the same training mainly shortens
vanilla replies (\cref{sec:matched,sec:analysis}).\par
\end{samepage}
\end{itemize}


\section{Preliminary}
\label{sec:cost}

\subsection{Autoregressive Decoding}
\label{sec:decoding}

A long-context request contains instructions, a document and a question. Prefill encodes this
prompt into a KV cache, and decoding generates the reply token by token. Let $P$ denote the
prompt length and $D$ the number of decoding steps. At step $s$, full-attention layers read a
shared visible key set $\mathcal{K}_s$, making per-step KV bytes proportional to
$|\mathcal{K}_s|$. A \emph{reading protocol} pairs prompting with a rule that updates
$\mathcal{K}_s$ from generated tokens. This protocol leaves prefill unchanged while controlling
both reply length and per-step context reads.

\subsection{Decoding Cost}
\label{sec:decode-cost}

Across $D$ decoding steps, full-attention layers read $A_{\mathrm{dec}} = \sum_{s=1}^{D} |\mathcal{K}_s|$
total KV positions. A roofline model converts step count and KV reads into modeled decode time
\begin{equation}
  T_{\mathrm{dec}} \;=\; D \left( \frac{2 N}{F\,\mu_F} \;+\; \frac{s_{\mathrm{loc}}}{W \mu_W} \right)
  \;+\; \frac{A_{\mathrm{dec}}\, b_{\mathrm{kv}}}{W \mu_W}.
  \label{eq:roofline}
\end{equation}
The first term charges each step for active parameters $N$ and fixed local-layer state
$s_{\mathrm{loc}}$. The second term charges full-attention KV reads at $b_{\mathrm{kv}}$ bytes per
position. Peak compute $F$ and memory bandwidth $W$ use utilizations $\mu_F = 0.40$ and
$\mu_W = 0.70$ under a large-batch bf16 B200 deployment \citep{da} (\cref{app:roofline}).

Throughout the paper, \emph{decode time} refers to $T_{\mathrm{dec}}$. It depends on both the
number of steps $D$ and the positions read per step $|\mathcal{K}_s|$. Shorter reasoning reduces
the former, whereas restricting context visibility reduces the latter.


\section{Method}
\label{sec:method}

\begin{figure*}[t]
\centering
\includegraphics[width=\textwidth]{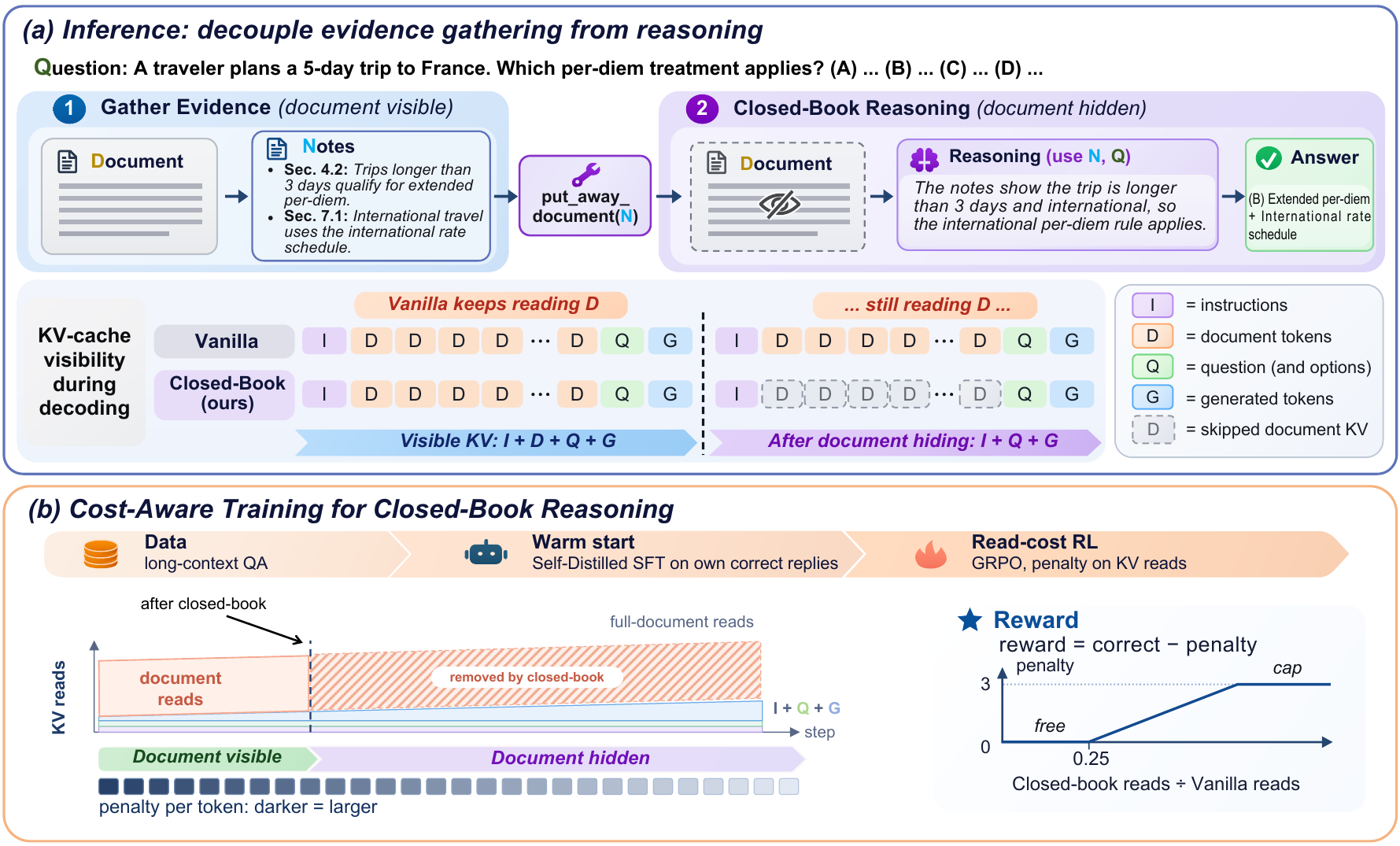}
\caption{\textbf{Closed-book protocol and training.}
(a)~With the document visible, the model records facts as notes (N) in a \tool{} call. After
the call, the engine skips the document's KV blocks for all remaining steps.
(b)~Self-distilled SFT warm-starts the protocol. RL rewards correct answers under a capped
penalty on KV reads, and each token is charged the reads after it. Plots in (b) are schematic.}
\label{fig:method}
\end{figure*}

Closed-book thinking uses notes to separate evidence gathering from subsequent reasoning.
The protocol defines when document access ends, and the engine skips document KV blocks after
that boundary. Training optimizes both answer accuracy and KV-read cost (\cref{fig:method}).

\subsection{Closed-Book Thinking}
\label{sec:closed-book}

With the document visible, the model records answer-relevant facts as notes. Completing the
notes switches decoding to a closed-book phase. Subsequent tokens attend only to the
instructions, question, notes and generated history, without reading the document's KV.
The notes serve both as the working representation for subsequent reasoning and as the control boundary that ends document access.

Let $\mathcal{P}$ be the prompt positions, $\mathcal{C} \subseteq \mathcal{P}$ the document
positions, and $\mathcal{G}_s$ the generated positions preceding step $s$. The protocol sets
\[
  \mathcal{K}_s =
  \begin{cases}
    \mathcal{P} \cup \mathcal{G}_s, & \text{document visible},\\
    (\mathcal{P} \setminus \mathcal{C}) \cup \mathcal{G}_s, & \text{closed-book}.
  \end{cases}
\]
It hides the full document span rather than scoring or selecting individual passages.
The transition is one-way. Once hidden, the document stays hidden for the rest of the reply and
contributes no direct KV reads (\cref{sec:decode-cost}).

\subsection{Tool-Call Protocol}
\label{sec:protocols}
\label{sec:tool}

The protocol declares \tool(\texttt{notes}) in each model's native tool-call format for both
thinking and non-thinking modes. The prompt asks for factual notes, one per line, before
working out the answer. Completing the call ends document access. \Cref{app:tags} reports a
tag-based variant for non-thinking decoding.

In thinking mode, plain \tagname{notes} tags sit inside the \tagname{think} block, where the
model often reasons over the visible document before closing the notes (\cref{app:pilot}).
\emph{Forced start} with a native tool call prevents this delay by placing note-taking before
the main thinking turn. The engine supplies the call opening as the initial output tokens,
closing the initial thinking block empty on Qwen3.6-27B. At call completion, the engine hides
the document and inserts a tool-response turn. This turn supplies the fixed text ``The Context
is now hidden. Continue from your notes and the Question.'' No external tool executes, and the
model then opens a fresh thinking block to produce the answer (\cref{app:prompts}). In
non-thinking mode, the chat template disables thinking while keeping the tool, instructions and
fixed response unchanged. All forced tokens count as decoding steps.

\subsection{KV-Block Skipping}
\label{sec:implementation}

A vLLM plugin \citep{vllm} updates each request's visibility state before every decoding step.
It supplies full-attention kernels with a compacted block table containing only visible prompt
blocks and all generated blocks (\cref{fig:method}a). The kernels therefore avoid loading hidden
document KV. Prefill, sliding-window and linear-attention layers, and prefix caching are
unchanged. Hidden blocks remain allocated, so the mask reduces memory reads rather than cache
capacity.

We report token-exact reads. The engine applies the mask at kernel-block granularity, shared
with training. On audited thinking replies, its block-level reads exceed the token-exact count by
0.14--0.33\% on average. An offline replay checks its accounting (\cref{app:implementation}).

\subsection{Training}
\label{sec:training}

Training combines a self-distilled SFT warm start with cost-aware RL (\cref{fig:method}b).
We apply the same recipe to both models in both decoding modes, and each model is distilled from
its own replies.

\paragraph{Self-distilled SFT.}
In each model and mode, the base model samples closed-book and vanilla replies. We select one
correct, format-valid reply per protocol and question, retaining questions qualifying under
both. For Qwen3.6-27B with thinking, a 32K-token prompt--reply limit leaves 3{,}311 training
and 181 validation questions. The other three settings retain 3{,}253--3{,}353 training and
173--183 validation questions, and each model is fine-tuned for one epoch.

\paragraph{Cost-aware RL.}
Starting from SFT, we use GRPO \citep{deepseekmath} with reward $R_i=c_i-\lambda h_i$, where
\begin{equation}
  h_i = \min\!\Big(\kappa/\lambda,\; \max\big(0,\; A_i/a_{\mathrm{ref}} - f\big)\Big).
  \label{eq:reward}
\end{equation}
Here $c_i \in \{0,1\}$ indicates answer correctness, and \emph{prompt-charged reads} $A_i$ add
fixed non-document prompt queries to $A_{\mathrm{dec}}$ (\cref{app:accounting}). The reference
$a_{\mathrm{ref}}$ is the base model's vanilla read count on the same question and decoding mode.
A free-read fraction $f = 0.25$ sets the unpenalized budget, while $\lambda = 1$ and
$\kappa = 3$ set the penalty slope and cap.

\paragraph{Cost-to-go credit assignment.}
A sequence-level advantage would make reasoning tokens pay for reads already spent on notes.
We instead use each token's \emph{cost-to-go}, defined as its later reads capped at $h_i$.
The cost-to-go and token advantage are
\begin{equation}
  \begin{aligned}
    C_{i,t} &= \min\!\Big(\frac{\sum_{s>t} a_{i,s}}{a_{\mathrm{ref}}},\; h_i\Big),\\
    \hat A_{i,t} &= (c_i-\bar c) - \lambda(C_{i,t}-\bar C_t).
  \end{aligned}
  \label{eq:cost-to-go}
\end{equation}
Here $a_{i,s}$ counts the KV positions read at step $s$ of reply $i$. The baselines $\bar c$
and $\bar C_t$ are means over the $G$ replies to one question, without division by the group's
standard deviation (\cref{app:training}). Note tokens affect subsequent document access, while
reasoning tokens do not pay for earlier note-taking. Correctness rewards retaining evidence for
the answer.

RL trains on the 812--908 questions where the four base-model replies of the same model and
mode are not all correct. Rollouts and policy updates use the same visibility mask as
inference, and forced tokens carry no loss.

In each setting, a matched-training vanilla control shares the questions, optimization recipe,
seed and $a_{\mathrm{ref}}$, differing only in the reading protocol. Both protocols are
evaluated at step 150 of a single RL run (\cref{app:training}).


\section{Experimental Setup}
\label{sec:setup}

\paragraph{Data.} Evaluation covers 1{,}614 questions across the 15 long-context sources from
\citet{da}, with up to 128 questions per source. These sources span RULER \citep{ruler}, QMSum
\citep{longbench,qmsum}, LongBench v2 \citep{longbenchv2}, LooGLE \citep{loogle} and
ZeroSCROLLS \citep{zeroscrolls,quality}. Documents average 28.9K Qwen tokens and reach 245K,
and each question uses a fixed binary rubric (\cref{app:data}). For training, both models share
a pool of 3{,}862 questions from six separate corpora and synthetic retrieval tasks. Training
documents span 8K--32K tokens after filtering for evaluation overlap (\cref{app:training}). A
240-question development split shares documents, but not questions, with the test split on two
sources.

\paragraph{Models and decoding.} We use Qwen3.6-27B \citep{qwen36} and Gemma-4-31B-it
\citep{gemma4} in thinking and non-thinking modes, with their model-card sampling settings.
We call each model--mode combination a setting.
Replies are capped at 32{,}768 tokens with thinking and 8{,}192 without it, with a shared
loop-detection guard (\cref{app:prompts}). Every configuration runs on the same engine with two
sampling seeds, averaged per question.

\paragraph{Baselines.} In every setting, we compare closed-book against vanilla decoding and
Declarative Attention (DA) \citep{da}. Closed-book is evaluated zero-shot, after SFT, and after
SFT + cost RL, alongside a matched-training vanilla control (\cref{sec:training}). DA delivers
2{,}048-token document chunks as simulated tool responses and switches among global,
chunk-focused and local attention. All methods share the prompt order (instructions, document,
question) and answer format. For DA, placing instructions before the document matches this
shared layout while preserving its chunking and attention rules (\cref{app:prompts}). In
non-thinking mode, tool-based DA drops to 42.7\% accuracy on Gemma-4-31B (\cref{tab:all-rows}).
In thinking mode, Qwen3.6-27B under tag-based DA often calls the chunk-delivery tool after
thinking, ending 21.7\% of development replies without an answer. Declaring DA's attention modes
as tools eliminates these incomplete replies (\cref{app:prompts}). \Cref{tab:main} therefore
gives DA its stronger interface per mode, using tags without thinking and tools with thinking,
while closed-book uses one tool protocol throughout.

\paragraph{Answer evaluation.} The primary metric is rubric-based accuracy of the final
\tagname{answer} block, judged by Qwen3.5-4B in thinking mode \citep{qwen35,llmjudge}.
Restricting the judge's input to this block gives both decoding modes the same evaluation
format. Full-response accuracy, a secondary metric, scores the entire reply after thinking
(\cref{app:rows}). Across two checks totaling 930 non-thinking replies, agreement with
Doubao-Seed-2.1-Pro is 97.7--98.4\%, with Cohen's $\kappa \approx 0.94$ (\cref{app:judge}).

\paragraph{Metrics and uncertainty.} We report answer accuracy and modeled decode time,
giving each data source equal weight. Accuracy differences are in percentage points, and time
ratios compare mean decode times. The 95\% confidence intervals use paired bootstrap
resampling of questions within each source \citep{dror2018}. The full statistical procedure
is in \cref{app:prereg}.


\section{Results}
\label{sec:results}

\begin{table*}[t]
\caption{\textbf{Main results on long-context question answering.}
Accuracy (\%) and modeled decode-time ratio to vanilla of the same model and mode.
\textbf{Bold} marks the best values per model and mode, including ties. Shading marks trained closed-book.}
\label{tab:main}
\centering
\footnotesize
\setlength{\tabcolsep}{2.4pt}
\renewcommand{\arraystretch}{1.10}
\begin{tabular}{@{}>{\raggedright\arraybackslash}m{0.20\textwidth}*{12}{>{\raggedleft\arraybackslash}m{\dimexpr(0.80\textwidth-24\tabcolsep)/12\relax}}@{}}
\toprule
 & \multicolumn{2}{c}{\textbf{RULER}} & \multicolumn{2}{c}{\textbf{QMSum}} & \multicolumn{2}{c}{\textbf{\shortstack{LongBench\\v2}}} & \multicolumn{2}{c}{\textbf{LooGLE}} & \multicolumn{2}{c}{\textbf{ZeroSCROLLS}} & \multicolumn{2}{c}{\textbf{Overall}} \\
\cmidrule(lr){2-3}\cmidrule(lr){4-5}\cmidrule(lr){6-7}\cmidrule(lr){8-9}\cmidrule(lr){10-11}\cmidrule(lr){12-13}
\textbf{Method} & Acc.$\uparrow$ & Time$\downarrow$ & Acc.$\uparrow$ & Time$\downarrow$ & Acc.$\uparrow$ & Time$\downarrow$ & Acc.$\uparrow$ & Time$\downarrow$ & Acc.$\uparrow$ & Time$\downarrow$ & Acc.$\uparrow$ & Time$\downarrow$ \\
\midrule
\rowcolor{groupshade}
\multicolumn{13}{l}{\textbf{A. Non-thinking}} \\
\addlinespace[2pt]
\multicolumn{13}{l}{\textit{Qwen3.6-27B}} \\
\addlinespace[1pt]
Vanilla & \best{100.0} & 1.00 & 89.8 & 1.00 & 72.6 & 1.00 & 79.8 & 1.00 & \best{70.9} & 1.00 & 84.1 & 1.00 \\
DA & 97.6 & 1.37 & 89.8 & 2.14 & 75.8 & 1.07 & 77.3 & 1.29 & 66.0 & 1.10 & 83.0 & 1.11 \\
Closed-book & 99.9 & 0.66 & 91.8 & 0.77 & 76.3 & 0.53 & 80.5 & 0.50 & 69.3 & 0.88 & 85.1 & 0.58 \\
\quad + SFT & \best{100.0} & 0.60 & 94.1 & 0.82 & \best{77.1} & 0.46 & 79.7 & 0.55 & \best{70.9} & 0.97 & \best{85.6} & 0.54 \\
\rowcolor{methodshade} \quad \textbf{+ SFT + cost RL} & \best{100.0} & \best{0.55} & \best{94.5} & \best{0.44} & 76.0 & \best{0.11} & \best{83.2} & \best{0.22} & 64.8 & \best{0.11} & 85.2 & \best{0.14} \\
\addlinespace[2pt]
\multicolumn{13}{l}{\textit{Gemma-4-31B}} \\
\addlinespace[1pt]
Vanilla & \best{100.0} & 1.00 & 92.2 & 1.00 & 75.7 & 1.00 & 82.7 & 1.00 & 66.5 & 1.00 & 85.1 & 1.00 \\
DA & 99.9 & 0.90 & 92.6 & 1.39 & 77.5 & 1.63 & \best{84.0} & 1.38 & \best{66.9} & 1.17 & \best{85.9} & 1.47 \\
Closed-book & \best{100.0} & 0.52 & \best{93.4} & 0.52 & \best{78.1} & 0.49 & 83.1 & 0.63 & 66.5 & 0.63 & \best{85.9} & 0.53 \\
\quad + SFT & \best{100.0} & 0.52 & 92.6 & 0.54 & 78.0 & 0.65 & 82.9 & 0.70 & 65.7 & 0.62 & 85.7 & 0.64 \\
\rowcolor{methodshade} \quad \textbf{+ SFT + cost RL} & \best{100.0} & \best{0.51} & 93.0 & \best{0.48} & 76.8 & \best{0.35} & 82.2 & \best{0.62} & 66.4 & \best{0.52} & 85.3 & \best{0.42} \\
\midrule
\rowcolor{groupshade}
\multicolumn{13}{l}{\textbf{B. Thinking}} \\
\addlinespace[2pt]
\multicolumn{13}{l}{\textit{Qwen3.6-27B}} \\
\addlinespace[1pt]
Vanilla thinking & \best{99.9} & 1.00 & \best{94.1} & 1.00 & 79.4 & 1.00 & 84.1 & 1.00 & \best{72.7} & 1.00 & 87.3 & 1.00 \\
DA & 97.7 & 1.22 & 93.0 & 0.83 & 77.6 & 1.00 & 84.0 & 0.88 & 70.6 & 0.91 & 85.7 & 0.97 \\
Closed-book & 99.0 & 0.33 & 93.0 & 0.21 & 72.0 & 0.17 & 81.4 & 0.19 & 66.0 & \best{0.29} & 83.5 & 0.19 \\
\quad + SFT & 99.7 & 0.32 & 93.4 & 0.22 & 74.8 & \best{0.16} & 81.4 & 0.22 & 66.4 & \best{0.29} & 84.5 & 0.19 \\
\rowcolor{methodshade} \quad \textbf{+ SFT + cost RL} & 99.6 & \best{0.23} & \best{94.1} & \best{0.14} & \best{83.6} & \best{0.16} & \best{84.5} & \best{0.14} & 67.4 & 0.31 & \best{87.7} & \best{0.17} \\
\addlinespace[2pt]
\multicolumn{13}{l}{\textit{Gemma-4-31B}} \\
\addlinespace[1pt]
Vanilla thinking & \best{100.0} & 1.00 & 92.1 & 1.00 & 82.2 & 1.00 & 82.9 & 1.00 & 67.0 & 1.00 & 86.9 & 1.00 \\
DA & 97.0 & 1.20 & 93.3 & 1.49 & 77.0 & 1.22 & \best{85.5} & 1.41 & \best{68.8} & 1.21 & 85.4 & 1.25 \\
Closed-book & \best{100.0} & 0.36 & 89.0 & 0.33 & 82.1 & 0.20 & 82.9 & 0.35 & \best{68.8} & 0.31 & 86.9 & 0.24 \\
\quad + SFT & \best{100.0} & 0.36 & 91.7 & 0.28 & 81.5 & \best{0.17} & 82.8 & 0.36 & 65.6 & 0.29 & 86.5 & 0.23 \\
\rowcolor{methodshade} \quad \textbf{+ SFT + cost RL} & \best{100.0} & \best{0.34} & \best{95.3} & \best{0.25} & \best{85.9} & \best{0.17} & \best{85.5} & \best{0.22} & 67.6 & \best{0.27} & \best{88.7} & \best{0.20} \\
\bottomrule
\end{tabular}

\end{table*}

\subsection{Vanilla Accuracy at a Fraction of the Decode Time}
\label{sec:training-results}

After SFT and cost RL, closed-book matches or exceeds vanilla accuracy in all four model--mode
settings at $0.14$--$0.42\times$ the modeled decode time (\cref{tab:main}).

With thinking, Qwen3.6-27B matches vanilla thinking's accuracy, 87.7\% against 87.3\%, at
$0.17\times$ its decode time (\cref{tab:matched}). Training recovers the zero-shot accuracy
gap, mostly during RL rather than SFT (\cref{tab:main}).

On the primary answer-block metric (\cref{sec:setup}), trained closed-book on Qwen3.6-27B with
thinking is also 3.6 points more accurate than non-thinking vanilla decoding at $0.58\times$ its decode
time. When the whole reply is judged, this gain is smaller and its interval includes zero
(\cref{app:rows}).

Against DA, trained closed-book reduces decode time in every setting while matching or
improving accuracy (\cref{tab:main}).

\subsection{Closed-Book Without Training}
\label{sec:results-zeroshot}
\label{sec:results-nonthinking}

A single closed-book tool protocol transfers zero-shot across both models and both modes. In
non-thinking mode, zero-shot closed-book keeps vanilla accuracy at $0.58\times$ and $0.53\times$
the decode time on Qwen3.6-27B and Gemma-4-31B (\cref{tab:all-rows}). In thinking mode, the time
savings grow further. Zero-shot Gemma-4-31B already matches vanilla thinking's accuracy, while
Qwen3.6-27B closes its initial gap after training (\cref{tab:main}).

Even under its stronger interface per mode, DA's decode time stays near or above vanilla's,
with thinking per-step cost near vanilla's (\cref{tab:main,tab:all-rows}). Repeatedly switching
chunks by tags or tool calls is both mode-sensitive and insufficient for cheaper decoding.

\subsection{Shorter Replies versus Cheaper Steps}
\label{sec:matched}

\begin{table*}[t]
\caption{\textbf{Two reading protocols under the same SFT and cost RL.}
Accuracy difference (points) and modeled decode-time ratio to untrained vanilla of the same
model and mode. The last group compares closed-book against matched vanilla.
Each value has a 95\% interval below it.}
\label{tab:matched}
\centering
\footnotesize
\renewcommand{\arraystretch}{1.05}
\begin{tabular*}{\textwidth}{@{\extracolsep{\fill}}l cc cc cc@{}}
\toprule
 & \multicolumn{2}{c}{\textbf{Vanilla + SFT + cost RL}} & \multicolumn{2}{c}{\textbf{Closed-book + SFT + cost RL}} & \multicolumn{2}{c}{\textbf{Closed-book vs.\ matched vanilla}} \\
\cmidrule(lr){2-3}\cmidrule(lr){4-5}\cmidrule(l){6-7}
\textbf{Setting} & $\Delta$Acc. & Time$\downarrow$ & $\Delta$Acc. & Time$\downarrow$ & $\Delta$Acc. & Time$\downarrow$ \\
\midrule
\rowcolor{groupshade}
\multicolumn{7}{l}{\textbf{Non-thinking}} \\
Qwen3.6-27B & \resultci{$-2.2$}{\ci{-3.9}{-0.3}} & \resultci{0.07}{\ci{0.06}{0.09}} & \cellcolor{methodshade}\resultci{$+1.1$}{\ci{-0.7}{+2.9}} & \cellcolor{methodshade}\resultci{0.14}{\ci{0.12}{0.16}} & \resultci{$+3.2$}{\ci{+1.6}{+4.9}} & \resultci{1.93}{\ci{1.72}{2.14}} \\
Gemma-4-31B & \resultci{$-5.5$}{\ci{-7.5}{-3.5}} & \resultci{0.14}{\ci{0.12}{0.16}} & \cellcolor{methodshade}\resultci{$+0.2$}{\ci{-0.9}{+1.4}} & \cellcolor{methodshade}\resultci{0.42}{\ci{0.36}{0.51}} & \resultci{$+5.7$}{\ci{+3.8}{+7.7}} & \resultci{2.99}{\ci{2.50}{3.65}} \\
\midrule
\rowcolor{groupshade}
\multicolumn{7}{l}{\textbf{Thinking}} \\
Qwen3.6-27B & \resultci{$+1.6$}{\ci{+0.3}{+2.9}} & \resultci{0.28}{\ci{0.22}{0.40}} & \cellcolor{methodshade}\resultci{$+0.4$}{\ci{-1.0}{+1.7}} & \cellcolor{methodshade}\resultci{0.17}{\ci{0.16}{0.19}} & \resultci{$-1.2$}{\ci{-2.4}{-0.1}} & \resultci{0.62}{\ci{0.44}{0.79}} \\
Gemma-4-31B & \resultci{$-0.2$}{\ci{-1.8}{+1.4}} & \resultci{0.30}{\ci{0.25}{0.36}} & \cellcolor{methodshade}\resultci{$+1.8$}{\ci{+0.4}{+3.2}} & \cellcolor{methodshade}\resultci{0.20}{\ci{0.19}{0.23}} & \resultci{$+1.9$}{\ci{+0.3}{+3.9}} & \resultci{0.67}{\ci{0.55}{0.82}} \\
\bottomrule
\end{tabular*}

\end{table*}

\begin{figure*}[t]
\centering
\includegraphics[width=\textwidth]{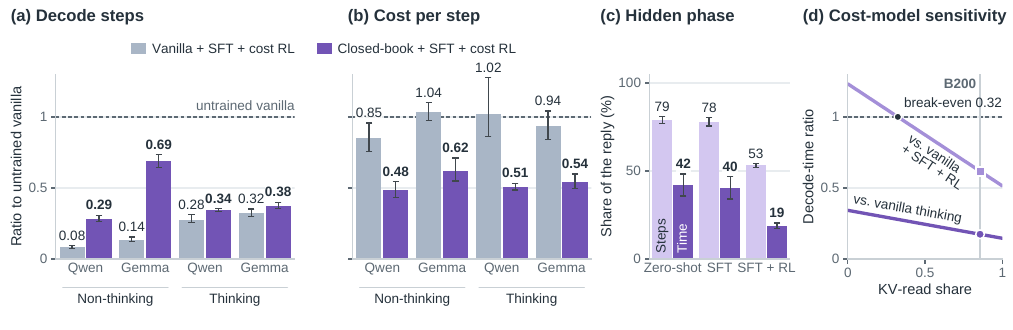}
\caption{\textbf{Training shortens replies. Only closed-book also makes steps cheaper.}
(a)~Decode steps and (b)~cost per step after the same SFT and cost RL, as ratios to each
setting's untrained vanilla (dashed line).
(c,\,d)~Closed-book on Qwen3.6-27B with thinking.
(c)~Share of steps and decode time after the document is hidden.
(d)~Decode-time ratio versus the KV-read share of the reference's decode time.
Whiskers show 95\% intervals.}
\label{fig:mechanism}
\end{figure*}

\Cref{tab:matched} applies the same SFT and cost RL to vanilla decoding in all four settings.
Trained vanilla lowers decode time by shortening its replies while each step stays about as
costly. Closed-book makes each step cheaper in every setting (\cref{fig:mechanism}a,b,
\cref{sec:ablation}).

Where replies are already short, further length compression hurts accuracy. Without thinking,
trained vanilla reaches lower decode time by shortening replies, losing 2.2 and 5.5 points on
Qwen3.6-27B and Gemma-4-31B. Closed-book instead lowers decode time through cheaper steps while
preserving vanilla accuracy (\cref{tab:matched}).

With thinking, closed-book takes $0.62\times$ and $0.67\times$ trained vanilla's decode time.
Relative to trained vanilla, it gains 1.9 accuracy points on Gemma-4-31B and trades 1.2 points
on Qwen3.6-27B (\cref{tab:matched}). The accuracy trade-off thus varies by model, whereas the
per-step saving holds across all settings.


\section{Analysis}
\label{sec:analysis}

\subsection{Cheaper Steps under Matched Training}
\label{sec:ablation}

Under the same SFT and cost RL, closed-book lowers per-step cost in every model--mode setting,
whereas vanilla mainly reduces the number of steps (\cref{fig:mechanism}a,b). Relative to
untrained vanilla, per-step cost remains at $0.85$--$1.04\times$ for trained vanilla and falls
to $0.48$--$0.62\times$ for trained closed-book.

Hiding the document produces the cheaper steps. Charged with the document kept visible, the
trained trace on Qwen3.6-27B with thinking rises from $0.51\times$ to $0.97\times$ in per-step
cost. This matches trained vanilla while changing only the accounting, not the generated
answers (\cref{app:analysis}).

In this setting, closed-book writes longer replies than the matched-training baseline (617
against 501 steps) but incurs less modeled decode time through cheaper steps (\cref{tab:all-rows}). Its
accuracy is 1.2 points lower (\cref{tab:matched}). \Cref{sec:strata} locates this gap.

\subsection{Fuller Notes, Shorter Reasoning}
\label{sec:phase-cost}

On Qwen3.6-27B with thinking, training yields fuller notes and shorter reasoning. Relative
to zero-shot closed-book, notes grow from a median of 18 to 57 words and retain more
annotated evidence (\cref{app:analysis}). Accuracy improves at similar decode cost
(\cref{tab:main}).

The document-hidden phase holds just over half of trained closed-book's decode steps but
about a fifth of its modeled decode time (\cref{fig:mechanism}c). Most remaining cost lies in
recording evidence before closure.

\subsection{Sensitivity to the Cost Model}
\label{sec:sensitivity}

Within the linear model of \cref{eq:roofline}, any decode-time ratio lies between the step
ratio and the read ratio. Relative to vanilla thinking, trained closed-book reduces both
factors and saves time across the entire cost-weight sweep (\cref{fig:mechanism}d). Against
matched-training vanilla, it uses $1.23\times$ the steps but only $0.51\times$ the reads.
Closed-book is therefore cheaper whenever KV reads exceed the break-even share, well below the
86\% share on our large-batch B200 model. This saving holds wherever reading long-document KV
dominates decoding.

\begin{figure}[t]
\centering
\includegraphics[width=\textwidth]{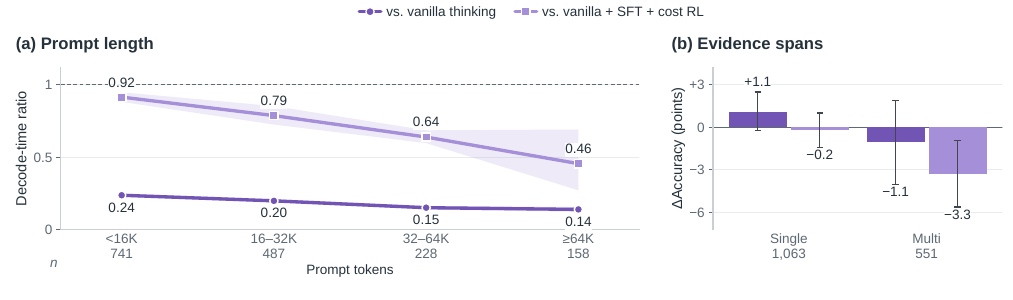}
\caption{\textbf{Savings grow with prompt length. Accuracy holds on single-span tasks.}
Closed-book after SFT and cost RL, Qwen3.6-27B with thinking.
(a)~Decode-time ratio by prompt length.
(b)~Accuracy difference by evidence structure.
Bands and whiskers show 95\% intervals.}
\label{fig:strata}
\end{figure}

\subsection{Where Closed-Book Pays Off}
\label{sec:strata}

\paragraph{Prompt length.} Longer documents make each hidden step more valuable. Relative to
vanilla thinking, trained closed-book's decode time falls from $0.24\times$ for prompts under
16K tokens to $0.14\times$ for prompts of 64K and above (\cref{fig:strata}a). Against
matched-training vanilla, the time ratio halves over the same range because hidden steps avoid
reading the dominant document span. For intermediate prompt lengths, closed-book is also both
more accurate and less costly than non-thinking vanilla decoding (\cref{app:strata}).

\paragraph{Evidence structure.} Under DA's source categories \citep{da}, the accuracy gap
against matched-training vanilla concentrates in multi-span sources. Against untrained vanilla
thinking, closed-book's accuracy-difference intervals include zero in both groups
(\cref{fig:strata}b). On the four sources with annotated evidence, notes retain 61\% of
evidence words for single-span questions against 35\% for multi-span ones
(\cref{app:analysis}). Document length determines the read saving per hidden step. Gathering
distributed evidence determines what the notes must preserve.

\subsection{Qualitative Analysis}
\label{sec:examples}

\Cref{app:examples} presents test replies illustrating three patterns, and \cref{fig:examples}
plots cumulative decode-time curves for two of them.

\paragraph{Notes hold the evidence.} Closed-book writes the facts the answer needs into a short note before the
document disappears. On a prompt that joins two books, it records Creamer's distinction
between mixed and multi-method research before hiding the document. On a customs-statute
question, both models note the \$20 default and the Minister's exception before hiding the
document.

\paragraph{Every step after the notes is cheap.} In the two-book example, vanilla thinking
finds the evidence early but keeps rereading the full prompt while quoting and verifying it.
Closed-book's cumulative decode-time curve flattens once the notes call ends, reaching
\casebookscbtime\,s against vanilla thinking's \casebooksvanillatime\,s. Most of its cost
accrues before the call ends, consistent with \cref{sec:phase-cost}. Under matched training,
the BIG-bench example likewise has fewer vanilla steps but greater decode cost.

\paragraph{Reasoning from notes.} In a chat log, the relevant sentence says that
the user missed a nephew's eighth-grade graduation last month. Vanilla thinking rereads it and answers ``last
month''. Closed-book records the fact and, with the document hidden, infers that eighth grade began the year
before.


\section{Related Work}
\label{sec:related}

\paragraph{KV efficiency and attention control.}
KV eviction and compression retain selected positions \citep{h2o,snapkv,li2026visual,li2026agtao}, while
query-aware selection and sparse attention restrict what each step reads \citep{quest,infllm,nsa}.
R-KV compresses the reasoning trace itself \citep{rkv,gao2026aero}. DA \citep{da} and On-Demand Attention
\citep{oda} let the model declare the context it needs. Closed-book ends document access when
its notes call completes, a one-way transition. It controls \emph{which steps}
read the document, rather than \emph{which positions} a document-visible step reads.

\paragraph{Efficient reasoning.}
Chain-of-thought prompting and RL-trained thinking models trade decoding steps for accuracy
\citep{cot,deepseekr1,qwen3,li2026look}. Length penalties, budgets and pruning reduce the number of steps
\citep{l1,thinkprune,laser,li2026thinking}, while long-context RL trains reasoning over long inputs
\citep{qwenlongl1,loongrl}. Closed-book adds document visibility to these length-oriented
controls. Its read-cost reward charges a step according to the context it reads, allowing
training to allocate tokens between note-taking and reasoning from notes.

\paragraph{Notes, memory and context compression.}
Reading agents keep notes and revisit the text \citep{readagent,memwalker}. Memory agents manage
context across calls \citep{memgpt,memagent}, and folding methods compress interaction history
\citep{agentfold,contextfolding}. Chain-of-Note and Self-Notes write notes without hiding the source
\citep{chainofnote,selfnotes}. Retrieval and prompt compression shorten the input before prefill
\citep{retrievallong,llmlingua,recomp}. Closed-book instead preserves the full document in prefill
and changes its visibility within one decoding stream.


\section{Limitations and Conclusion}
\label{sec:limitations}

\paragraph{Limitations.}
Cost is modeled with the large-batch roofline of \citet{da}, not measured in wall-clock time.
Hidden KV blocks remain allocated, and prefill is unchanged (\cref{app:e2e}). Each trained model
comes from a single training run, so its intervals reflect question-level rather than
training-seed variation.

\paragraph{Conclusion.}
Closed-book thinking ends document access when the model finishes taking notes.
Subsequent reasoning operates over those notes without reading the document's KV.
On Qwen3.6-27B with thinking, the trained model matches vanilla thinking's accuracy at
$0.17\times$ its modeled decode time.
Matched-training comparisons show that closed-book also lowers per-step cost, beyond the
gains from shorter replies.
Document access thus complements reply length as a control on long-context reasoning cost.

\section*{Impact Statement}
This work aims to lower the compute and energy of long-context inference. We see no specific
negative use beyond those of language models in general. Notes can omit information that the
document contains, and the document cannot be reopened after the notes. In high-stakes settings,
answers should not rest on the notes alone.

\bibliographystyle{plainnat}
\bibliography{references}

\clearpage
\beginappendix
\let\onecolumn\relax  

\appendix
\crefalias{section}{appendix}
\crefalias{subsection}{subappendix}
\onecolumn
\raggedbottom

\section{Prompts and Protocols}
\label{app:prompts}

\paragraph{Common elements.} Every method uses the system prompt ``You are a helpful assistant.'' and
the answer specification of \citet{da}. This specification places the final answer inside
\tagname{answer}\ldots\ctag{answer} and defines the format for each question type. Multiple-choice
replies give the option letter, cloze replies give the missing words, factual replies give the
value, and summaries use 2--3 sentences.

\paragraph{Vanilla.} The shared prompt layout orders \textbf{INSTRUCTIONS}, the answer
specification, \textbf{Context} and \textbf{Question}. The instructions read ``Find the answer to
the Question based solely on information in the Context below. Reason through the context step by
step.'' Vanilla thinking uses the same prompt with thinking enabled.

\paragraph{Closed-book.} Closed-book extends the vanilla prompt with one tool, \tool. Its tool
description is ``Put the Context away once you have noted the facts you need from it. After this
call the Context is hidden from you; the instructions, the Question, your notes and everything you
have written stay visible.'' Its single string parameter \texttt{notes} is described as ``The facts
from the Context needed to answer every part of the Question, one per line: a short label, a colon
and the exact value (a name, number, date or short phrase).'' In the prompt, the following
instruction replaces ``Reason through the context step by step.''
\begin{quote}\small
Call the \texttt{put\_away\_document} tool as soon as you have found the facts you need, before
working out the answer: keep your thinking before the call to locating those facts in the Context.
Pass as \texttt{notes} only the facts from the Context that you need to answer every part of the
Question, one per line: a short label, a colon, and the exact value (a name, number, date or short
phrase); for a summary, its key points in a few words each; for a question about many items (for
example, counting or classifying them), one line per item, such as \texttt{Item 7: yes}. The call
puts the Context away: after it, the Context is hidden from you, so work out the answer using only
your notes and the Question. Call the tool exactly once. After the call and your remaining
thinking, reply with the \texttt{<answer>} block alone.
\end{quote}
With thinking, the engine forces the call opening as the initial output tokens.
The forced openings appear below, with \verb!\n! denoting a newline.
\begin{flushleft}\footnotesize
Qwen3.6-27B (19 tokens)\quad \verb!</think>\n\n<tool_call>\n<function=put_away_document>\n<parameter=notes>\n!\\
Gemma-4-31B (12 tokens)\quad \verb!<|tool_call>call:put_away_document{notes:<|"|>!
\end{flushleft}
At call completion, the engine forces the chat template's tool turn and opens a new thinking block.
This turn renders the fixed response ``The Context is now hidden. Continue from your notes and the
Question.'' The forced turn uses 30 tokens on Qwen3.6-27B and 32 on Gemma-4-31B. The engine locates
the document span in the rendered prompt and hides it after the first complete \tool\ call. Without
thinking, the chat template renders the same tool, instructions and fixed response with thinking
disabled. On Qwen3.6-27B without thinking, the generation prompt already closes the empty thinking
block. The forced start therefore drops its leading \verb!</think>\n\n!, and the forced tool turn
opens no thinking block.

\paragraph{DA.} Simulated \texttt{get\_magic\_chunk} tool responses deliver the document in chunks of
about 2{,}048 tokens after the instructions. The prompt ends with the user turn ``\textbf{Question}
\{question\} Answer it following the instructions above.'' Directional references in the instructions
refer to the chunks ``below''. Without thinking, DA uses its more accurate tag protocol (83.0\%
against 81.7\% with tools on Qwen3.6-27B, and 85.9\% against 42.7\% on Gemma-4-31B,
\cref{tab:all-rows}). With thinking, the three modes are declared as tools \texttt{global},
\texttt{focus(magic\_chunks)} and \texttt{local}. Each mode lasts until the next call, and the engine
returns the fixed tool response ``OK''. Chunking, prompt order and visible spans remain unchanged. On
60 development questions with thinking, the tag protocol left 21.7\% of Qwen3.6-27B replies without
an answer. In those cases, the model issued a native \texttt{get\_magic\_chunk} call after thinking
and stopped. This dropped accuracy to 65.0\%, compared with 90.0\% for both the tool protocol and
vanilla thinking.

\paragraph{Decoding.} Without thinking, replies are capped at 8{,}192 generated tokens, and generation
stops at \ctag{answer}. If a 64-token window repeats three times or generation nears the cap, the
engine forces the answer tag and allows 64 more tokens. Qwen uses temperature 0.7,
top-$p$ 0.8, top-$k$ 20 and presence penalty 1.5. Gemma uses temperature 1.0, top-$p$ 0.95 and top-$k$ 64.
With thinking, replies are capped at $\min(32{,}768,\ \text{context limit} - P)$ tokens.
Generation stops at \ctag{answer} outside the thinking. A 64-token $n$-gram repeated eight times triggers
a length exit, which first closes an open thinking block. Qwen uses temperature 1.0, top-$p$ 0.95 and
top-$k$ 20. Gemma uses the same settings as without thinking. Self-distilled traces use these settings.
Training rollouts use their length limits and stopping rules, with an 8{,}192-token cap with thinking.

\section{Implementation and Accounting}
\label{app:implementation}
\label{app:accounting}

\paragraph{vLLM plugin.} The plugin runs in vLLM's V1 GPU model runner. Before the attention metadata
of a step is built, it advances each request's protocol state machine over the generated tokens.
It then gives the full-attention KV groups block-table rows compacted to the kept blocks. These contain
the visible spans rounded outward to kernel blocks (16 tokens on Qwen3.6-27B, 32 on Gemma-4-31B), plus
every block of the reply.
Sliding-window and linear-attention groups, the persistent block table, the slot mapping and the KV
cache remain unmodified. Prefix-cached blocks shared across requests therefore stay intact, and
prefill steps are never masked.

\paragraph{Checks.} For each masked request, the worker sums token-level and block-level reads across
decoding steps. An offline state-machine replay verifies these totals and matches every test run. On
Qwen3.5-4B, masked decode steps match a masked HuggingFace reference on 100\% of argmax tokens. Their
mean absolute log-probability difference is 0.0036--0.0058, compared with 0.028 against the unmasked
causal reference. Without masking, the plugin path is token-identical to plain vLLM.

\paragraph{KV block boundaries.} Because kept blocks are read in full, hidden steps can still read up
to 15 edge document tokens on Qwen3.6-27B and 31 on Gemma-4-31B. All read counts in the paper are
token-exact. In thinking mode, block-level reads exceed token-exact decode reads by 0.14\% on trained
Qwen3.6-27B, 0.24\% on zero-shot Qwen3.6-27B, and 0.33\% on zero-shot Gemma-4-31B. Across all
replies, this gap never exceeds 1.83\%. Training uses the same block-level mask, so each training
query attends to the exact KV blocks read during generation.

\paragraph{Decode reads and prompt-charged reads.} For prompt length $P$, $D$ generated tokens and
visible sets $\mathcal{K}_s$, decode reads are $A_{\mathrm{dec}} = \sum_{s=1}^{D} |\mathcal{K}_s|$.
Adding prompt queries outside the document $\mathcal{C}$ gives the prompt-charged count
\begin{equation*}
  A \;=\; A_{\mathrm{dec}} - P + \!\!\sum_{q < P,\; q \notin \mathcal{C}}\!\! (q+1).
\end{equation*}
Here each prompt query attends causally to $q + 1$ positions, and $-P$ removes the last prompt
position shared with the first decoding step. Vanilla decoding with no hiding reads
$A_{\mathrm{dec}} = DP + D(D-1)/2$ positions. All replies to one prompt pay the same prompt charge.

\section{Roofline Model}
\label{app:roofline}

\paragraph{Decode.} \Cref{eq:roofline} models one B200 GPU in bf16 ($F = 2.25$~PFLOP/s, $W = 8$~TB/s,
$\mu_F = 0.40$, $\mu_W = 0.70$). The constants (\cref{tab:roofline-constants}) follow \citet{da}'s
formulas from each model's configuration. With their published steps and reads, our implementation
reproduces their Table~3 to within 0.25~ms. $D$ counts every generated token, including the thinking and the
tokens the engine forces.

\begin{table}[H]
\caption{Per-model constants of \cref{eq:roofline}.
Here $N$ is the active parameter count, and $b_{\mathrm{kv}}$ is the KV bytes per position across
full-attention layers. The term $s_{\mathrm{loc}}$ is the fixed per-step state of local layers. The
table also lists the per-step weight and local terms and the cost per $10^6$ decode reads.}
\label{tab:roofline-constants}
\centering
\small
\begin{tabular}{@{}l rrrrrr@{}}
\toprule
Model & $N$ (B) & $b_{\mathrm{kv}}$ (B) & $s_{\mathrm{loc}}$ (MB) & Weights/step (ms) & Local/step (ms) & $10^6$ reads (ms) \\
\midrule
Qwen3.6-27B & 27 & 65,536 & 78.45 & 0.0600 & 0.0140 & 11.70 \\
Gemma-4-31B & 31 & 81,920 & 838.86 & 0.0689 & 0.1498 & 14.63 \\
\bottomrule
\end{tabular}

\end{table}

\subsection{End-to-End Cost}
\label{app:e2e}
\label{sec:e2e}

The end-to-end time adds prefill of the whole prompt, the document counted once. Prefill is
compute-bound at $F\mu_F = 0.9$~PFLOP/s. Linear layers cost $2N$ FLOPs per prompt token.
Each full-attention layer costs $4H_q d$ FLOPs per query--key pair, or
$4 H_q d \cdot P(P+1)/2$ per layer under causal attention. Sliding-window layers use
$\min(i+1, W_{\mathrm{sw}})$ keys per query $i$. Each Gated DeltaNet layer costs about
$6 H_v d_k d_v$ FLOPs per token. Weight reads take less than 1\% of the compute time and are omitted.

Document hiding leaves prefill unchanged. When each question prefills its document anew, decoding
accounts for about a quarter of Qwen3.6-27B vanilla thinking's modeled end-to-end time. Under this
single-query accounting, trained closed-book takes $0.80\times$ the full-request time
(\cref{tab:all-rows}). Disaggregated serving assigns separate resources to prefill and decoding
\citep{distserve,splitwise}, making the decoding budget a distinct optimization target. When cached
document KV is reused across questions, document prefill is amortized and decoding dominates the
remaining cost.

\section{Data, Judging and Statistics}
\label{app:data}
\label{app:judge}

\paragraph{Test split.} The evaluation suite covers 15 sources across five benchmarks. It includes
five RULER needle tasks (single 1--3, multi-key 2 and 3), LongBench QMSum, and ZeroSCROLLS QuALITY
and SpaceDigest. It also includes four LongBench v2 tasks (multi-doc QA, single-doc QA, code
repository, dialogue history) and three LooGLE tasks (summarization, long-dependency QA,
short-dependency cloze). After filtering prompts above 249{,}856 tokens, we sample up to 128 items per
source with a fixed seed, totaling 1{,}614 items. Three smaller sources contribute all available items
(code repository 18, QuALITY 21, dialogue history 39). Documents average 28.9K tokens on Qwen3.6-27B
and 29.5K on Gemma-4-31B, with medians of 15.9K and 16.3K and a 245K maximum. On QMSum and dialogue
history, the development split shares documents, but not questions, with the test split.

\paragraph{Questions and rubrics.} Three sources ship without usable questions (LongBench v2
multi-doc QA, single-doc QA and LooGLE summarization). For these sources, Doubao-Seed-2.1-Pro writes
one question and reference answer per document half in the document's language, replacing the Gemini
generator in \citet{da}. For every test item, Doubao-Seed-2.1-Pro also generates a binary rubric from
the context, question and reference answer, while QMSum keeps its native rubric. Each rubric contains
at most five bullets. The first bullet states the exact correct answer, so the judge needs no context
access. The rubric allows paraphrases, names plausible distractors and gives no partial credit.

\paragraph{Judge.} Qwen3.5-4B with thinking serves as the judge (temperature 1.0, top-$p$ 0.95,
top-$k$ 20, presence penalty 1.5). Given the question, judged text and rubric, it returns
\texttt{\{"correct": boolean\}}. The judge ignores case, minor morphological variation, equivalent
numeric formats, typography and wrapper text, while penalizing substantive answer changes. Evaluation
extracts text after the final thinking block. Answer accuracy scores the final \tagname{answer}
block, whereas full-response accuracy scores the entire post-thinking text. Replies missing an answer
or ending inside a thinking block are scored wrong directly. Unparseable judge verdicts are retried up
to three times before being scored wrong.

\paragraph{Validation.} On 450 stratified replies from our DA reproduction, the judge agrees with
Doubao-Seed-2.1-Pro on 98.4\% of items (Cohen's $\kappa = 0.94$). On 480 non-thinking test replies
from closed-book and vanilla decoding, agreement is 97.7\% (95\% Wilson interval $[95.9, 98.7]$,
$\kappa = 0.94$). Rejudging 1{,}500 paired non-thinking replies with Doubao-Seed-2.1-Pro shifts
accuracy differences by $-1.9$ to $+1.9$ points, with every 95\% interval including zero.

\paragraph{Confidence intervals.}
\label{app:prereg}
We average sampling seeds within each question and weight data sources equally. Paired bootstrap
resampling draws questions within each source, preserving the pairing between methods. We use 10{,}000
resamples and percentile intervals \citep{dror2018}. Accuracy differences are in percentage points,
and decode-time ratios are ratios of source-weighted means.

\section{Training Details}
\label{app:training}

\paragraph{Data.} The training items come from GovReport, PG-19, arXiv, COLD Cases, EDGAR-CORPUS
and Wikipedia. Contexts are single documents or concatenations of 3--8 shorter ones, 8K--32K
tokens long. Doubao-Seed-2.1-Pro writes one question, a reference answer and a binary rubric for
each half of 1{,}536 contexts (3{,}072 items). Another 1{,}000 items are synthetic retrieval tasks (needles, multi-key lookup and variable
tracking) using our templates and haystacks from these corpora. A training document is discarded if it shares more than 0.5\% of its 13-word
shingles with the text of any evaluation source. Items are split by document into 3{,}862 for
training and 210 held out. All training uses this split.

\paragraph{SFT.} With thinking, untrained Qwen3.6-27B samples two replies (seeds 0 and 1) per training
item under each protocol. A reply qualifies if the reward judge scores it correct and it follows the
protocol. For closed-book, the reply must complete exactly one tool call before the final answer. We
sample one qualifying reply per item and protocol from the 3{,}646 items where both protocols qualify.
Dropping items where either reply exceeds 32K tokens leaves 3{,}492 items per protocol (3{,}311
training and 181 validation). Each protocol trains for one epoch (103 steps of 32 sequences) with
sequence parallelism 2 and a cosine schedule (5\% warm-up). The learning rate is $10^{-6}$, chosen over
$3 \times 10^{-6}$ and $10^{-5}$ in a ten-step probe. Forced tokens carry no loss.

\paragraph{GRPO.} We implement GRPO in verl \citep{hybridflow} and train for 150 steps with seed 0 and
learning rate $10^{-6}$. Each step samples 8 replies for 16 prompts (temperature 1.0, top-$p$ 1.0, up
to 8{,}192 tokens) and runs two optimizer updates. Training uses token-mean loss aggregation and
clipping range $[0.8, 1.28]$ \citep{dapo}, without KL or entropy regularization. Rollouts run on vLLM
with our plugin (tensor parallel 2, four replicas), and the actor computes log-probabilities under the
same visibility mask. Omitting standard-deviation normalization keeps the trade-off between cost and
correctness at a consistent reward scale across groups. For each item and mode, $a_{\mathrm{ref}}$ is
the prompt-charged reads of the untrained vanilla reply (seed 0). Doubao-Seed-2.1-Pro scores answer
blocks on generated items, while rule-based matchers score synthetic items. RL filters out the 3{,}029
items where all four base-model replies (two per protocol) are correct, retaining 833 items (65
synthetic). Both protocols train on these items in identical order with the 4{,}608 linear-attention
decay parameters frozen. Each RL step takes about 7 minutes on eight H800 GPUs.

\paragraph{Per-token penalty.} In \cref{eq:cost-to-go}, $a_{i,s}$ counts token-exact positions
rather than rounded KV blocks. The prompt offset $o_i=A_i-\sum_s a_{i,s}$ follows
\cref{app:accounting}. To form $\bar C_t$, we set $C_{j,t}=0$ beyond the end of reply $j$.
The implemented leave-one-out baseline averages the other $G-1$ replies at the same step.
Since $C_{i,t}-\bar C_t=\frac{G-1}{G}(C_{i,t}-\bar C_{-i,t})$, the main-text advantage equals
\[
\hat A_{i,t} \;=\; \tfrac{G-1}{G}\,(c_i - \bar c_{-i}) \;-\; \Lambda\,(C_{i,t} - \bar C_{-i,t}).
\]
Here $\Lambda=\lambda(G-1)/G=0.875$, and $\bar c_{-i}$ is the mean correctness of the other
replies. If $f\,a_{\mathrm{ref}} \ge o_i+a_{i,1}$ for each reply, the remaining reads cover
the capped excess cost, so $C_{i,1}=h_i$. Then $\hat A_{i,1}=R_i-\frac{1}{G}\sum_j R_j$,
the GRPO advantage of the sequence reward without standard-deviation normalization.

\paragraph{Other settings.} Qwen3.6-27B without thinking and Gemma-4-31B in both modes use the same
selection rules, hyperparameters, reward and 150 RL steps. Each setting uses its own self-distilled
traces and reference reads $a_{\mathrm{ref}}$. For Qwen3.6-27B without thinking, SFT retains 3{,}253
training and 173 validation items per protocol (101 updates of 32 sequences). For Gemma-4-31B, SFT
retains 3{,}328 training and 183 validation items without thinking, and 3{,}353 and 178 with thinking.
Across these three settings, RL retains 908, 842 and 812 items, respectively. Gemma-4-31B trains all
language-model parameters, with sequence parallelism 4 for the RL actor (12--13 minutes per step on
eight H800 GPUs).

\section{All Rows}
\label{app:rows}

\begin{table}[tp]
\caption{\textbf{All evaluated rows.}
Acc.\ and Acc.\ (full) score the answer block and the full reply. Steps and decode milliseconds
are means per reply. Time ratios are to vanilla of the same model and mode. For each model, rows
cover the tool protocol without thinking, including matched-training vanilla, the tag protocol
without thinking (\cref{app:tags}), and thinking.}
\label{tab:all-rows}
\centering
\tableformat
\begin{tabular}{@{}l ccc rr cc@{}}
\toprule
Method & Acc. & Acc.\ (full) & Valid (\%) & Steps & Decode (ms) & Decode time & End-to-end \\
\midrule
\multicolumn{8}{l}{\emph{Qwen3.6-27B, non-thinking}} \\
Vanilla & 84.1 & 86.4 & 98.4 & 523 & 278 & 1 & 1 \\
DA (tools) & 81.7 & 83.1 & 6.6 & 751 & 194 & 0.70 & 1.04 \\
Closed-book (tool), zero-shot & 85.1 & 86.8 & 95.5 & 509 & 161 & 0.58 & 0.97 \\
\quad + SFT & 85.6 & 87.9 & 95.5 & 518 & 151 & 0.54 & 0.97 \\
\quad + SFT + cost RL & 85.2 & 85.8 & 99.8 & 149 & 38 & 0.14 & 0.93 \\
Vanilla + SFT & 85.1 & 87.3 & 99.0 & 509 & 260 & 0.94 & 0.99 \\
\quad + SFT + cost RL & 81.9 & 81.5 & 99.8 & 44 & 20 & 0.07 & 0.91 \\
\midrule
\multicolumn{8}{l}{\emph{Qwen3.6-27B, non-thinking, tag protocol}} \\
Concise vanilla & 84.0 & 86.0 & 98.6 & 379 & 218 & 0.79 & 0.98 \\
DA (tags) & 83.0 & 84.7 & 96.2 & 764 & 310 & 1.11 & 1.07 \\
Closed-book, basic notes (tags) & 84.8 & 86.4 & 95.9 & 479 & 206 & 0.74 & 0.98 \\
Closed-book (tags) & 82.8 & 84.2 & 97.4 & 351 & 125 & 0.45 & 0.95 \\
\midrule
\multicolumn{8}{l}{\emph{Qwen3.6-27B, thinking}} \\
Vanilla thinking & 87.3 & 88.1 & 99.5 & 1,802 & 922 & 1 & 1 \\
DA (tools) & 85.7 & 86.0 & 14.9 & 1,781 & 895 & 0.97 & 1.05 \\
Closed-book (tool), zero-shot & 83.5 & 83.5 & 95.9 & 971 & 178 & 0.19 & 0.81 \\
\quad + SFT & 84.5 & 84.6 & 96.5 & 942 & 177 & 0.19 & 0.81 \\
\quad + SFT + cost RL & 87.7 & 87.7 & 99.5 & 617 & 161 & 0.17 & 0.80 \\
Vanilla thinking + SFT & 87.2 & 88.3 & 99.5 & 1,738 & 864 & 0.94 & 0.98 \\
\quad + SFT + cost RL & 88.9 & 88.9 & 99.9 & 501 & 261 & 0.28 & 0.82 \\
\midrule
\multicolumn{8}{l}{\emph{Gemma-4-31B, non-thinking}} \\
Vanilla & 85.1 & 86.2 & 98.9 & 293 & 226 & 1 & 1 \\
DA (tools) & 42.7 & 43.1 & 4.0 & 581 & 191 & 0.84 & 1.05 \\
Closed-book (tool), zero-shot & 85.9 & 86.6 & 99.4 & 253 & 119 & 0.53 & 0.98 \\
\quad + SFT & 85.7 & 86.3 & 99.3 & 265 & 145 & 0.64 & 0.99 \\
\quad + SFT + cost RL & 85.3 & 85.6 & 99.7 & 202 & 96 & 0.42 & 0.97 \\
Vanilla + SFT & 85.2 & 86.8 & 99.3 & 286 & 217 & 0.96 & 1.00 \\
\quad + SFT + cost RL & 79.6 & 79.6 & 99.5 & 40 & 32 & 0.14 & 0.95 \\
\midrule
\multicolumn{8}{l}{\emph{Gemma-4-31B, non-thinking, tag protocol}} \\
Concise vanilla & 84.3 & 85.6 & 99.3 & 213 & 158 & 0.70 & 0.98 \\
DA (tags) & 85.9 & 86.0 & 98.6 & 537 & 333 & 1.47 & 1.08 \\
Closed-book, basic notes (tags) & 84.9 & 85.9 & 99.0 & 306 & 134 & 0.59 & 0.98 \\
Closed-book (tags) & 84.7 & 85.3 & 98.4 & 250 & 106 & 0.47 & 0.97 \\
\midrule
\multicolumn{8}{l}{\emph{Gemma-4-31B, thinking}} \\
Vanilla thinking & 86.9 & 87.9 & 99.5 & 1,069 & 866 & 1 & 1 \\
DA (tools) & 85.4 & 85.5 & 4.6 & 1,401 & 1,083 & 1.25 & 1.10 \\
Closed-book (tool), zero-shot & 86.9 & 88.2 & 98.9 & 579 & 211 & 0.24 & 0.86 \\
\quad + SFT & 86.5 & 87.1 & 99.0 & 553 & 195 & 0.23 & 0.85 \\
\quad + SFT + cost RL & 88.7 & 88.7 & 99.9 & 402 & 177 & 0.20 & 0.85 \\
Vanilla thinking + SFT & 87.4 & 88.7 & 99.5 & 1,109 & 933 & 1.08 & 1.02 \\
\quad + SFT + cost RL & 86.8 & 87.1 & 100.0 & 346 & 262 & 0.30 & 0.86 \\
\bottomrule
\end{tabular}

\end{table}

Valid requires an answer after any thinking, no loop exit or truncation, and at most one call.
For closed-book's tool form, the call must also complete before the answer. DA calls its tools
repeatedly by design, and the one-call criterion counts such replies as invalid. Accuracy does not
depend on Valid. Vanilla thinking takes $3.32\times$ (Qwen3.6-27B) and $3.83\times$ (Gemma-4-31B) the
decode time of non-thinking vanilla decoding. Judged on the full reply, trained closed-book on
Qwen3.6-27B with thinking is within $0.4$ points of vanilla thinking ($[-1.7, +0.9]$). On the same
metric, it exceeds non-thinking vanilla decoding by $+1.3$ points ($[-0.1, +2.8]$).

\section{Tag Form}
\label{app:tags}
\label{sec:tag}

Closed-book can also be written with plain tags, which needs no tool interface and lets the model
reopen the document. Without thinking, the prompt asks the model to begin with \tagname{notes} and list
the needed facts, one per line. A state machine hides the document when \ctag{notes} or
\tagname{answer} is completed and reveals it again if the model opens a new \tagname{notes} block. The
tag form places the following instructions between the first sentence of the vanilla instructions and
the answer specification.
\begin{quote}\small
Begin your response with \texttt{<notes>}. In it, list only the facts from the Context that you
need to answer every part of the Question, one per line: a label of at most three words, a
colon, and the exact value (a name, number, date or short phrase); for a summary, its key points
in a few words each; for a question about many items (for example, counting or classifying
them), one line per item, such as \texttt{Item 7: yes}. The Question stays visible to you, so do
not repeat it in the labels. For example:
\texttt{<notes>} Founder: Maria Lopez / Revenue 2019: \$4.2 billion \texttt{</notes>}
[one fact per line]. Do not reason, explain or cite sources inside the notes, and do not quote
passages. Then close it with \texttt{</notes>}. From then on the Context is hidden from you:
reason step by step using only your notes and the Question. If you realize that something is
missing, open a new \texttt{<notes>} block to see the Context again.
\end{quote}
\emph{Closed-book with basic notes} (\cref{tab:all-rows}) replaces the format sentences with ``In it,
write down only the facts from the Context that you need to answer every part of the Question, as
briefly as possible: exact names, numbers, dates or short phrases, one per line (for a summary, its
key points), not whole passages.'' \emph{Concise vanilla} appends ``Keep
your response as short as possible.'' to the vanilla instruction to reason step by step.

Both forms roughly halve decode time within 1.3 points of vanilla accuracy (\cref{tab:all-rows}). On
Qwen3.6-27B and Gemma-4-31B, the tag form takes $0.45\times$ and $0.47\times$ vanilla's decode time
($-1.3$ and $-0.4$ points). The tool form takes $0.58\times$ and $0.53\times$ vanilla's decode time
while improving accuracy by $+1.0$ and $+0.8$ points.

\subsection{Thinking-Protocol Pilot}
\label{app:pilot}

In thinking mode, plain \tagname{notes} tags sit inside the \tagname{think} block, so the model
often reasons over the visible document before closing the notes. On 240 development questions,
this tag form takes $0.59\times$ and $0.91\times$ vanilla thinking's decode time on Qwen3.6-27B
and Gemma-4-31B. The tool form with forced start lowers these ratios to $0.16\times$ and
$0.24\times$ (\cref{tab:pilot}).

\begin{table}[H]
\caption{\textbf{Thinking protocols on 240 development questions.}
Two seeds per question. Hidden is the percentage of steps without document KV.
Steps and Thinking give mean decode steps and thinking tokens. Differences and ratios are relative to vanilla thinking.
Development and test rubrics differ.}
\label{tab:pilot}
\centering
\tableformat
\begin{tabular}{@{}l r r r c c c@{}}
\toprule
Method & Hidden (\%) & Steps & Thinking & Acc. & $\Delta$Acc. & Decode time \\
\midrule
\multicolumn{7}{l}{\emph{Qwen3.6-27B}} \\
Vanilla thinking & 0 & 1,561 & 1,401 & 90.8 & -- & 1 \\
Closed-book, tool + forced start & 82 & 818 & 619 & 89.0 & $-1.9$ \ci{-4.4}{+0.4} & 0.16 \ci{0.14}{0.18} \\
Closed-book, tags inside thinking & 61 & 1,702 & 1,585 & 87.3 & $-3.5$ \ci{-6.0}{-1.0} & 0.59 \ci{0.56}{0.63} \\
DA (tools) & 27 & 1,512 & 1,385 & 87.5 & $-3.3$ \ci{-5.8}{-0.8} & 0.94 \ci{0.88}{0.99} \\
\multicolumn{7}{l}{\emph{Gemma-4-31B}} \\
Vanilla thinking & 0 & 818 & 610 & 90.4 & -- & 1 \\
Closed-book, tool + forced start & 74 & 411 & 218 & 89.8 & $-0.6$ \ci{-3.3}{+2.1} & 0.24 \ci{0.21}{0.27} \\
Closed-book, tags inside thinking & 21 & 764 & 589 & 91.9 & $+1.5$ \ci{+0.0}{+3.1} & 0.91 \ci{0.82}{1.02} \\
DA (tools) & 31 & 1,101 & 999 & 87.5 & $-2.9$ \ci{-6.0}{+0.0} & 1.22 \ci{1.08}{1.36} \\
\bottomrule
\end{tabular}

\end{table}

\section{Analysis Details}
\label{app:analysis}

\paragraph{Phase costs.} For a saved reply with $D$ steps and $P$ prompt positions, let $V$ count
document-visible steps and $H = D - V$ count hidden steps. The one-way tool protocol places all
visible steps before all hidden steps. The visible phase reads $A_{\mathrm{vis}} = VP + V(V-1)/2$
positions, leaving $A_{\mathrm{hid}} = A_{\mathrm{dec}} - A_{\mathrm{vis}}$ token-exact reads for the
hidden phase. Applying \cref{eq:roofline} to $(V,A_{\mathrm{vis}})$ and $(H,A_{\mathrm{hid}})$ gives
phase times that sum to the decode time. Replies that never close the document stay in the visible
phase. The shares in \cref{fig:mechanism}c are ratios of source-macro means, with the two seeds
averaged per question. On Qwen3.6-27B with thinking, training grows the visible phase from 202 to 289
steps while cutting the hidden phase from 769 to 328 steps.

\paragraph{Fixed-trace full visibility.} Keeping each closed-book prompt and generated sequence fixed,
full visibility would charge $A_{\mathrm{full}} = DP + D(D-1)/2$ reads. Only the read term of the cost
changes. For trained closed-book, the source-macro decode time is 161\,ms with the mask and 308\,ms
under full-visibility accounting, a ratio of $0.52\times$. \Cref{sec:ablation} divides the
full-visibility time by the trace's steps and by vanilla thinking's per-step cost, giving $0.97\times$.

\paragraph{Cost-weight sweep.}
Under \cref{eq:roofline}, a reference reply with $D_r$ steps and $A_r$ decode reads takes time
$T_r = c D_r + k A_r$. Here $c$ is the fixed per-step cost and $k$ is the cost per KV read. Let
$s = k A_r / T_r$ be the KV-read share of the reference's decode time. A candidate with $D_c$ steps
and $A_c$ reads then satisfies
\[
  T_c / T_r = (1 - s)\, D_c / D_r + s\, A_c / A_r .
\]
This ratio is linear in $s$ regardless of the individual values of $c$ and $k$. The candidate is cheaper
for all $s$ above $(D_c/D_r - 1) / (D_c/D_r - A_c/A_r)$ when $D_c > D_r$ and $A_c < A_r$.
We use source-macro means of $D$ and $A$, so the line passes through the reported decode-time
ratio at our model's share.

\paragraph{Notes.} We take the argument of the \tool{} call of each closed-book reply. Evidence coverage
uses the four sources whose items carry verbatim evidence quotes (LongBench v2 single- and
multi-document QA, LooGLE long-dependency QA and summarization). We measure the share of the quotes'
content words that also appear in the note, excluding stop words and words of the question.
We average this share within each source and then over sources.
On Qwen3.6-27B with thinking, training increases median note length from 18 to 57 words and raises
evidence coverage from 40\% to 48\%.

\paragraph{Prompt length.}
\label{app:strata}
\Cref{tab:strata} bins questions by the prompt length of vanilla thinking on Qwen3.6-27B. Bootstrap
resampling is within each bin.

\begin{table}[H]
\caption{\textbf{Trained closed-book by prompt length on Qwen3.6-27B with thinking.}
Accuracy difference with its 95\% interval, then decode-time ratio. CB denotes closed-book and V denotes vanilla.}
\label{tab:strata}
\centering
\tableformat
\resizebox{\textwidth}{!}{
\begin{tabular}{@{}l cccc@{}}
\toprule
Comparison & $<$16K & 16--32K & 32--64K & $\ge$64K \\
\midrule
Questions & 741 & 487 & 228 & 158 \\
\midrule
CB + SFT + RL vs V thinking & $-1.8$ \ci{-3.6}{-0.1}; 0.24 & $-0.7$ \ci{-2.3}{+0.8}; 0.20 & $+5.2$ \ci{+0.4}{+10.1}; 0.15 & $+0.3$ \ci{-9.8}{+9.0}; 0.14 \\
CB + SFT + RL vs non-thinking V & $+1.0$ \ci{-1.6}{+3.7}; 1.03 & $+4.4$ \ci{+1.9}{+7.0}; 0.64 & $+11.7$ \ci{+6.7}{+16.7}; 0.55 & $+3.9$ \ci{-5.6}{+12.3}; 0.48 \\
CB + SFT + RL vs V + SFT + RL & $-2.1$ \ci{-4.2}{-0.1}; 0.92 & $-1.6$ \ci{-2.8}{-0.4}; 0.79 & $+1.0$ \ci{-1.9}{+4.7}; 0.64 & $+0.7$ \ci{-5.8}{+7.1}; 0.46 \\
\bottomrule
\end{tabular}
}
\end{table}

\paragraph{Evidence structure.}
\Cref{tab:structure} uses DA's task categories \citep{da}. Single-span sources are the five
RULER tasks, QMSum, LongBench v2 multi-document QA and code repository, LooGLE summarization
and QuALITY. Multi-span sources are LongBench v2 single-document QA and dialogue history,
LooGLE long-dependency QA and short-dependency cloze, and SpaceDigest. Intervals use the
bootstrap of \cref{app:prereg} within each category.

\begin{table}[H]
\caption{\textbf{Trained closed-book by evidence structure on Qwen3.6-27B.}
Accuracy differences (points) and decode-time ratios with 95\% intervals.
$n_s$ counts sources and $n_q$ counts questions. Sources weigh equally within each cell.}
\label{tab:structure}
\centering
\tableformat
\begin{tabular}{@{}l l r r l l@{}}
\toprule
Reference & Sources & $n_s$ & $n_q$ & $\Delta$Acc. & Time \\
\midrule
Vanilla thinking & single-span & 10 & 1,063 & $+1.1$ \ci{-0.2}{+2.5} & 0.17 \ci{0.16}{0.19} \\
 & multi-span & 5 & 551 & $-1.1$ \ci{-4.0}{+1.9} & 0.18 \ci{0.16}{0.19} \\
\addlinespace[2pt]
Vanilla + SFT + RL & single-span & 10 & 1,063 & $-0.2$ \ci{-1.4}{+1.0} & 0.75 \ci{0.68}{0.82} \\
 & multi-span & 5 & 551 & $-3.3$ \ci{-5.6}{-0.9} & 0.55 \ci{0.34}{0.80} \\
\addlinespace[2pt]
Non-thinking vanilla & single-span & 10 & 1,063 & $+3.1$ \ci{+1.5}{+4.8} & 0.56 \ci{0.45}{0.72} \\
 & multi-span & 5 & 551 & $+4.6$ \ci{+1.3}{+7.9} & 0.59 \ci{0.48}{0.73} \\
\bottomrule
\end{tabular}

\end{table}

\clearpage
\section{Qualitative Examples}
\label{app:examples}

\begin{figure}[H]
\centering
\begin{casepanel}{(a) Same answer at \casebooksratio$\times$ the decode time}{LongBench v2 multi-document QA \textperiodcentered{} \casebooksprompt-token prompt}
{\footnotesize\textbf{Question.} \casebooksquestion}\par\vspace{2pt}
\begin{minipage}[t]{0.355\linewidth}\vspace{0pt}
\casehead{casegray}{Vanilla thinking}
\begin{casetrace}\scriptsize \casebooksvanilla\end{casetrace}
{\scriptsize\textit{The reply quotes the evidence sentence \casebooksrepeats{} times.}}
\casefoot{\casebooksvanillasteps}{\casebooksvanillatime}{\casebooksvanillamark}
\end{minipage}\hfill
\begin{minipage}[t]{0.355\linewidth}\vspace{0pt}
\casehead{casepurple}{Closed-book + SFT + cost RL}
\begin{casenotes}\scriptsize\textbf{Notes.} \casebooksnotes\end{casenotes}
\casehide{\casebookshidden}
\begin{casetrace}\scriptsize \casebooksafter\end{casetrace}
\casefoot{\casebookscbsteps}{\casebookscbtime}{\casebookscbmark}
\end{minipage}\hfill
\begin{minipage}[t]{0.265\linewidth}\vspace{0pt}
\includegraphics[width=\linewidth]{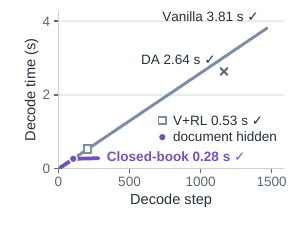}
\end{minipage}
\end{casepanel}
\vspace{2pt}
\begin{casepanel}{(b) Reasoning from notes avoids a literal distractor}{LongBench v2 dialogue history \textperiodcentered{} \casenephewprompt-token prompt}
{\footnotesize\textbf{Question.} \casenephewquestion\quad \casenephewoptions}\par
{\scriptsize\textcolor{casegray}{\textbf{In the chat log.} ``\casenephewevidence''}}\par\vspace{2pt}
\begin{minipage}[t]{0.355\linewidth}\vspace{0pt}
\casehead{casegray}{Vanilla thinking}
\begin{casetrace}\scriptsize \casenephewvanilla\end{casetrace}
\casefoot{\casenephewvanillasteps}{\casenephewvanillatime}{\casenephewvanillamark}
\end{minipage}\hfill
\begin{minipage}[t]{0.355\linewidth}\vspace{0pt}
\casehead{casepurple}{Closed-book + SFT + cost RL}
\begin{casenotes}\scriptsize\textbf{Notes.} \casenephewnotes\end{casenotes}
\casehide{\casenephewhidden}
\begin{casetrace}\scriptsize \casenephewafter\end{casetrace}
\casefoot{\casenephewcbsteps}{\casenephewcbtime}{\casenephewcbmark}
\end{minipage}\hfill
\begin{minipage}[t]{0.265\linewidth}\vspace{0pt}
\includegraphics[width=\linewidth]{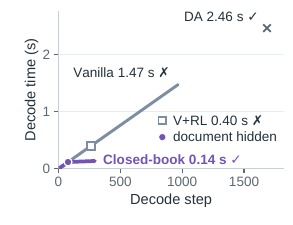}
\end{minipage}
\end{casepanel}
\caption{\textbf{Two test questions, Qwen3.6-27B with thinking.} One sampled reply per method, chosen for
illustration. Excerpts are verbatim, and [\ldots] marks cuts. Footers list decode steps and modeled decode time.
Plots show cumulative modeled decode time per step, with vanilla + SFT + cost RL ($\square$) and DA ($\times$)
marked at their final step.}
\label{fig:examples}
\end{figure}

\Cref{fig:examples} and the boxes below give the test replies discussed in \cref{sec:examples}.
Each example shows one sampled reply per method (seed fixed per example). Excerpts are verbatim, and [\ldots]
marks cuts. Footers list decode steps, modeled decode time and judged correctness on that seed.

\begin{casepanel}{Outdated element names in BIG-bench}{LooGLE \textperiodcentered{} Qwen3.6-27B \textperiodcentered{} \caseelementsprompt-token prompt}
{\footnotesize\textbf{Question.} \caseelementsquestion}\par\vspace{2pt}
\casecb{elements}\par\vspace{1pt}
\casecosts{elements}
\end{casepanel}

\begin{casepanel}{Same customs-duty question for both models}{LongBench v2 multi-document QA \textperiodcentered{} two customs statutes}
{\footnotesize\textbf{Question.} \casecustomsqwenquestion}\par\vspace{2pt}
\begin{minipage}[t]{0.485\linewidth}\vspace{0pt}
\casehead{casepurple}{Qwen3.6-27B (\casecustomsqwenprompt-token prompt)}
\casecb{customsqwen}
\end{minipage}\hfill
\begin{minipage}[t]{0.485\linewidth}\vspace{0pt}
\casehead{casepurple}{Gemma-4-31B (\casecustomsgemmaprompt-token prompt)}
\casecb{customsgemma}
\end{minipage}\par\vspace{2pt}
\textbf{\scriptsize Qwen3.6-27B}\quad \casecosts{customsqwen}\par
\textbf{\scriptsize Gemma-4-31B}\quad \casecosts{customsgemma}
\end{casepanel}

\end{document}